\documentclass[conference]{IEEEtran}
\usepackage[marginal]{footmisc}

\usepackage{geometry}
\usepackage{tikz}
\usepackage{circledsteps}
\usepackage{booktabs}
\usepackage{multirow}
\usepackage{multicol}
\usepackage{subfigure}
\usepackage{tikz}
\usepackage{circledsteps}
\usepackage{makecell}
\usepackage{subfigure}
\usepackage[normalem]{ulem}
\usepackage{cite}
\usepackage{amsmath,amssymb,amsfonts}
\usepackage{algorithmic}
\usepackage{graphicx}
\usepackage{textcomp}
\usepackage{xcolor}
\usepackage{soul}
\usepackage{subcaption}
\usepackage{arydshln}
\usepackage{amssymb}
\usepackage{colortbl}
\usepackage[table]{xcolor}

\newcommand{\LLS}[1]{\textcolor{black}{#1}}

\newcommand{\liorlyu}[1]{\textcolor{black}{#1}}

\begin{document}
\IEEEoverridecommandlockouts
\title{\Large\bf \liorlyu{Fast and Reliable TCAD Surrogate Modeling for Design-Technology Co-Optimization with \LLS{Uncertainty-Guided Recovery} }}

\author{
    \IEEEauthorblockN{
        Lyu Lyu\IEEEauthorrefmark{1},
        Guangxi Fan\IEEEauthorrefmark{1},
        Leyi Han\IEEEauthorrefmark{1},
        Zhenghua Wang\IEEEauthorrefmark{1},
        Xin Hong\IEEEauthorrefmark{1},\\
        Leilai Shao\IEEEauthorrefmark{1} (Corresponding author),
        Xiaolei Zhu\IEEEauthorrefmark{2},
        Linyang Li\IEEEauthorrefmark{3}
    }
    \IEEEauthorblockA{
        \IEEEauthorrefmark{1}Shanghai Jiao Tong University, Shanghai, China\\
        \IEEEauthorrefmark{2}Zhejiang University, Hangzhou, China\\
        \IEEEauthorrefmark{3}Shanghai AI Laboratory, Shanghai, China\\
        Corresponding author: Leilai Shao (leilaishao@sjtu.edu.cn)
    }
}

\makeatletter
\def\ps@IEEEtitlepagestyle{%
  \def\@oddfoot{\mycopyrightnotice}%
  \def\@evenfoot{}%
}
\makeatother
\def\mycopyrightnotice{%
  \begin{minipage}{\textwidth}
    \footnotesize
    ~ \hfill\\~\\
  \end{minipage}
  \gdef\mycopyrightnotice{}% just in case
}

\maketitle

{\small\bf Abstract---\liorlyu{Surrogate models have emerged as a promising approach to improve the computational efficiency in design–technology co-optimization (DTCO). However, the reliability of surrogate models and \LLS{ the impact of unavoidable surrogate errors on cross-level optimizations haven't been well addressed.} To \LLS{tackle these challenges}, this paper proposes a unified \LLS{DTCO} framework for 2 nm GAAFETs, integrating a GNN-based TCAD surrogate model, conformal prediction (CP), and sparse-data-based recovery. The proposed surrogate model predicts I--V/C--V characteristics and electrostatic potential distributions, achieving an approximately 3,300× speedup over conventional TCAD simulations. A tailored CP method, termed Conformal Generalized Emulation Regression (CGER), provides narrower prediction intervals while maintaining the desired coverage, enabling reliability assessment and uncertainty-guided TCAD sampling for unreliable devices. Experiments on real DTCO trajectories show an error below \LLS{2}\% on representative standard cells and ring oscillators and an overall 58.2× speedup compared with TCAD simulation.}}

\liorlyu{
\begin{IEEEkeywords}
Design Technology Co-Optimization, Surrogate Model, GAAFET, Conformal Prediction, TCAD, AI4EDA
\end{IEEEkeywords}}

\section{Introduction}
\label{introduction}
\liorlyu{Driven by Moore's law, semiconductor technology has advanced toward the gate-all-around (GAA) era, enabling continued improvements in transistor density, performance, and energy efficiency. This evolution has made design--technology co-optimization (DTCO) essential for jointly optimizing device, process, and circuit designs~\cite{Samsung2022CICC}. However, DTCO faces several bottlenecks, especially high computational costs, increased tape-out risks, and prolonged development cycles~\cite{Seoul2026ASPDAC}.}

\liorlyu{
Recently, graph neural network (GNN)-based surrogate modeling has emerged as a promising approach to accelerating TCAD simulations. Compared with neural compact models (NCMs) that primarily predict terminal electrical characteristics, GNN-based surrogates can additionally predict spatially resolved physical quantities, such as electrostatic potential distributions~\cite{Fan2025}. In 2025, Fan et al.~\cite{Fan2025} proposed a graph-based encoding framework for 2D silicon MOSFETs. In 2026, Zhang et al.~\cite{Zhang2026} introduced a Graph Transformer with dual positional encodings to improve data efficiency for 45 nm planar MOSFETs. Xia et al.~\cite{Xia2026} developed a GAT-based surrogate for I--V prediction of 180-nm MOSFETs. All these studies report substantial simulation speedups,
but their application in DTCO remains limited by the lack of C--V modeling, explicit reliability assessment, and consistent accuracy. Table~\ref{tab:comparison} compares existing GNN-based TCAD surrogate models with our work.}

\begin{figure}[t]
    \centering
    \includegraphics[width=\columnwidth]{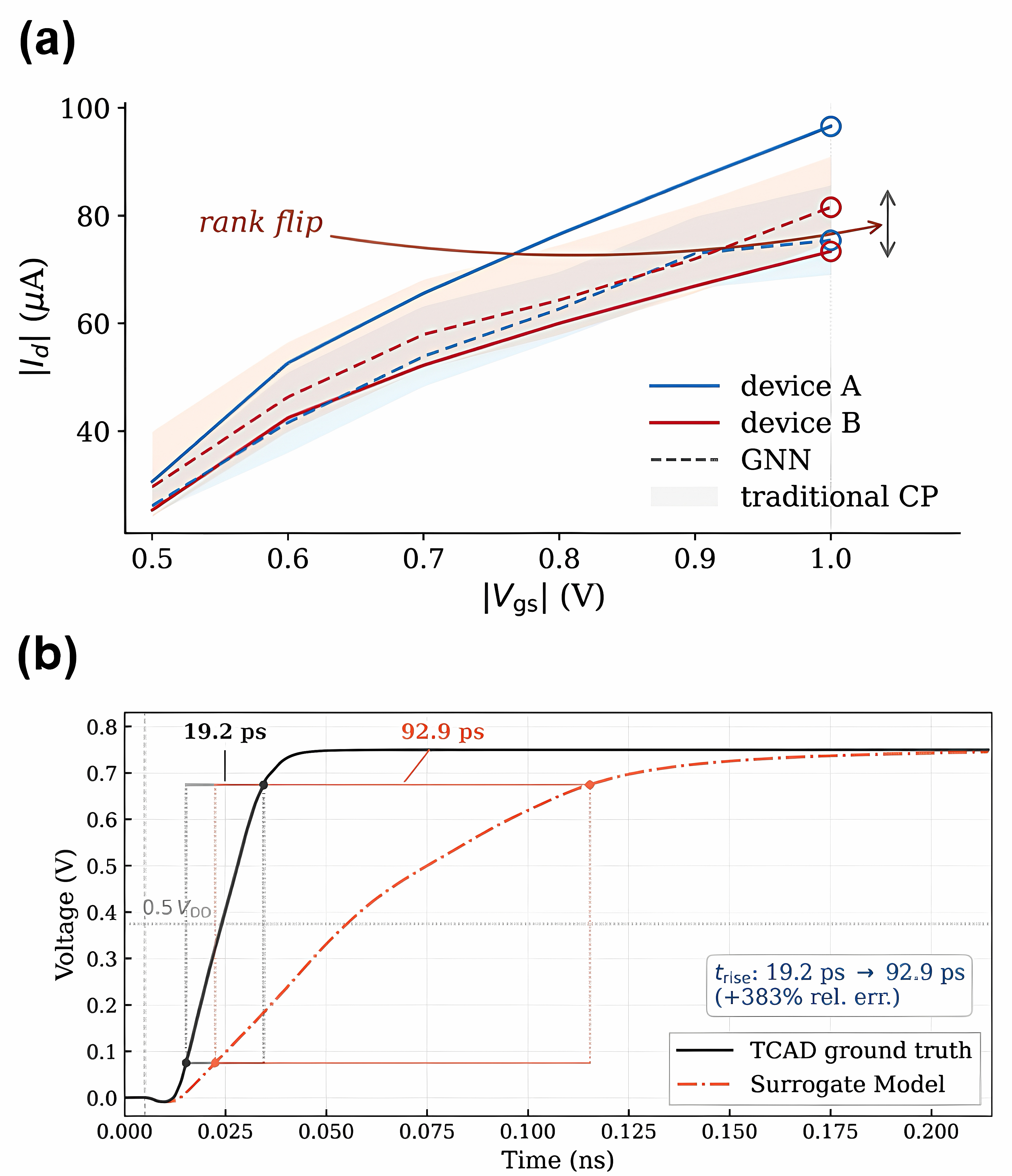}
    \caption{'Disaster' induced by unaware surrogate errors in cross-level DTCO iterations. (a) \LLS{Surrogate error induced} rank reversal leads to false optima at the device level. (b)  \LLS{Surrogate errors at the device level could lead to critical discrepancies in} circuit-level performance.}
    \label{fig:rank_flip}
\end{figure}

\liorlyu{
In particular, surrogate models face a trade-off between scalability and prediction accuracy~\cite{Novkin2025}, as expanding the process parameter domain can degrade prediction accuracy for certain configurations. More critically, the black-box nature of machine learning (ML) models makes it difficult to identify such unreliable configurations before deployment. Consequently, unrecognized surrogate errors may mislead the optimization of key metrics, such as $I_{\mathrm{on}}$ and $I_{\mathrm{off}}$, and circuit PPA, by reversing the performance rankings of candidate devices and leading to false optima, as illustrated in Fig.~\ref{fig:rank_flip}. Such erroneous decisions pose substantial risks in DTCO, where \LLS{unreliable results could cause significant  waste of resources and delay in research development during pathfinding}~\cite{Patel2022}.}

\begin{table}[h]
\centering
\caption{Comparison of GNN-based TCAD surrogate models.}
\label{tab:comparison}
\renewcommand{\arraystretch}{1.15}
\setlength{\tabcolsep}{5pt}
\resizebox{\columnwidth}{!}{
\begin{tabular}{lccccc}
\hline
\textbf{Work} &
\textbf{Device} &
\textbf{C--V} &
\textbf{SPICE Sim.} &
\textbf{Reliability} &
\textbf{Accuracy($R^2$)} \\
\hline
Fan et al.~\cite{Fan2025}
& 2D Si MOSFET
& -- & -- & --
& $0.98$ \\

Zhang et al.~\cite{Zhang2026}
& 45-nm MOSFET
& -- & -- & --
& $0.99$ \\

Xia et al.~\cite{Xia2026}
& 180-nm MOSFET
& -- & -- & --
& $0.96$ \\

\hline
\textbf{Ours}
& \textbf{2-nm GAAFET}
& \checkmark & \checkmark & \checkmark
& \textbf{$0.99$} \\
\hline
\end{tabular}
}
\end{table}

\liorlyu{Conformal prediction (CP) is an emerging statistical methodology for quantifying uncertainty, providing distribution-free prediction intervals with guaranteed coverage~\cite{Romano2019CQR}. Given a target coverage level (e.g., 90\%), interval width reflects predictive uncertainty, with narrower intervals indicating higher model confidence and more efficient CP methods at comparable coverage levels. However, conventional CP methods may exhibit limited effectiveness across different input regions \cite{Gibbs2025}, particularly in tasks involving highly nonlinear responses spanning multiple orders of magnitude \cite{Simm2026}, such as transistor electrical characteristics in TCAD.}

\begin{figure*}[h]
    \centering
    \includegraphics[width=\textwidth]{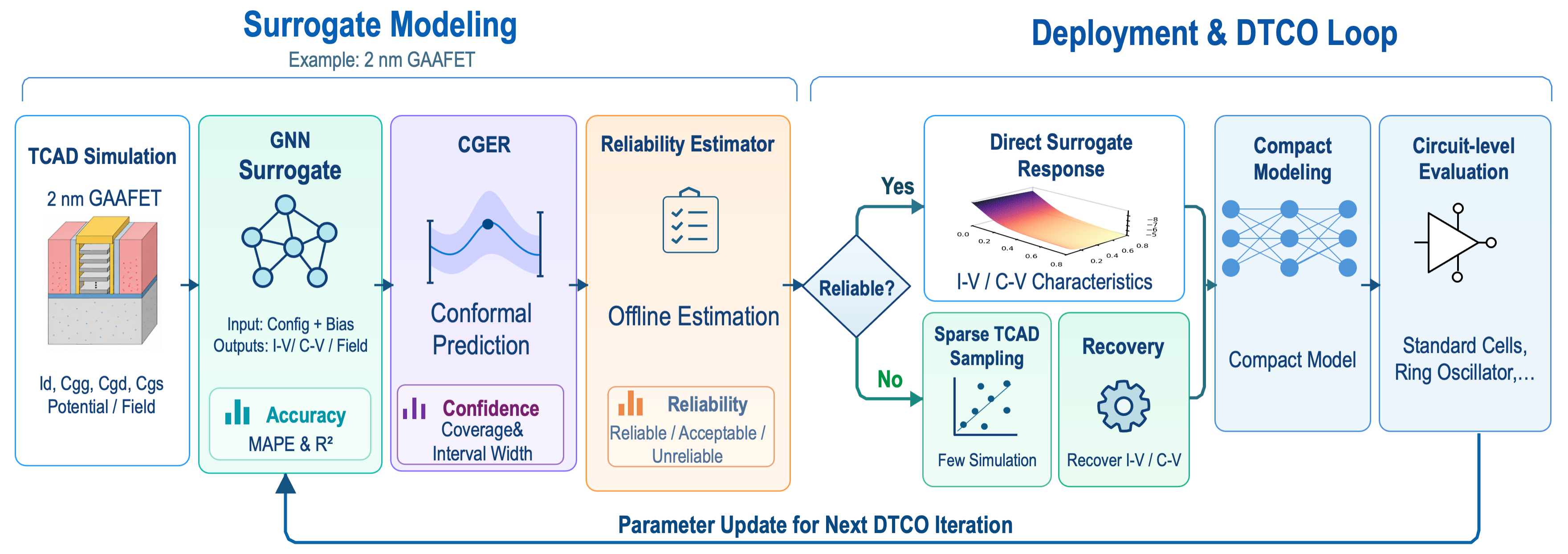}
    \caption{Overall workflow of the proposed framework. The source code will be released upon acceptance, along with a TCAD simulation dataset covering thousands of FinFET and GAAFET configurations.} %\TODO{the reliability estimation part should be Online estimation right? because it performs estimation in the loop w/o pause the DTCO iterations. Or you want to illustrate the training phase, it is offline? Then the bottom arrow for next dtco iteration should point to the pretrained GNN. It is kind of confusing.}}
    \label{fig:flowchart}
\end{figure*}

\liorlyu{We propose a reliability-aware DTCO framework integrating GNN-based TCAD surrogate modeling, CP, sampling guided by uncertainty and sparse-data recovery, as illustrated in Fig.~\ref{fig:flowchart}. The framework is able to predict I--V/C--V characteristics and physical fields, assess device reliability through a tailored CP method named Conformal Generalized Emulation Regression (CGER), and selectively perform TCAD sampling for unreliable configurations guided by uncertainty before circuit-level evaluation.}
\liorlyu{The main contributions of this work are summarized as follows:}

\liorlyu{\textbf{Comprehensive TCAD Surrogate Modeling for Advanced GAAFETs:}
We developed a GNN-based TCAD surrogate model for 2-nm GAAFETs, enabling prediction of I--V/C--V characteristics and internal electrostatic potential distributions. The model bridges device-level prediction and circuit evaluation while achieving a 3,300$\times$ inference speedup over conventional TCAD simulations.}

\liorlyu{\textbf{Hierarchical Uncertainty Quantification and Reliability Assessment:}
We introduce CGER, a tailored conformal prediction method that provides sharper and more informative uncertainty estimates while maintaining the target marginal coverage. By integrating CGER with reliability assessment, our framework estimates the reliability of devices and flags potentially unreliable configurations without requiring additional TCAD ground truths at deployment.}

\liorlyu{\textbf{Reliability-Guided Recovery for End-to-End DTCO:}
We propose an uncertainty-guided TCAD sampling and sparse-data recovery strategy that corrects unreliable surrogate predictions without retraining the surrogate model. Validated through standard-cells and ring-oscillator (RO) simulations on real DTCO trajectories, the complete framework achieves a 58.2$\times$ end-to-end speedup with circuit-level errors below 2\% in HSPICE.}

%%%%%%%%%%%%%%%%%%%%%%%%%%%%%%%%%%%%%%%%%%%%%%%%%
\section{Methodology}
\subsection{GNN-Based TCAD Surrogate Modeling}

\begin{figure}[h]
\centering
\includegraphics[width=\columnwidth]{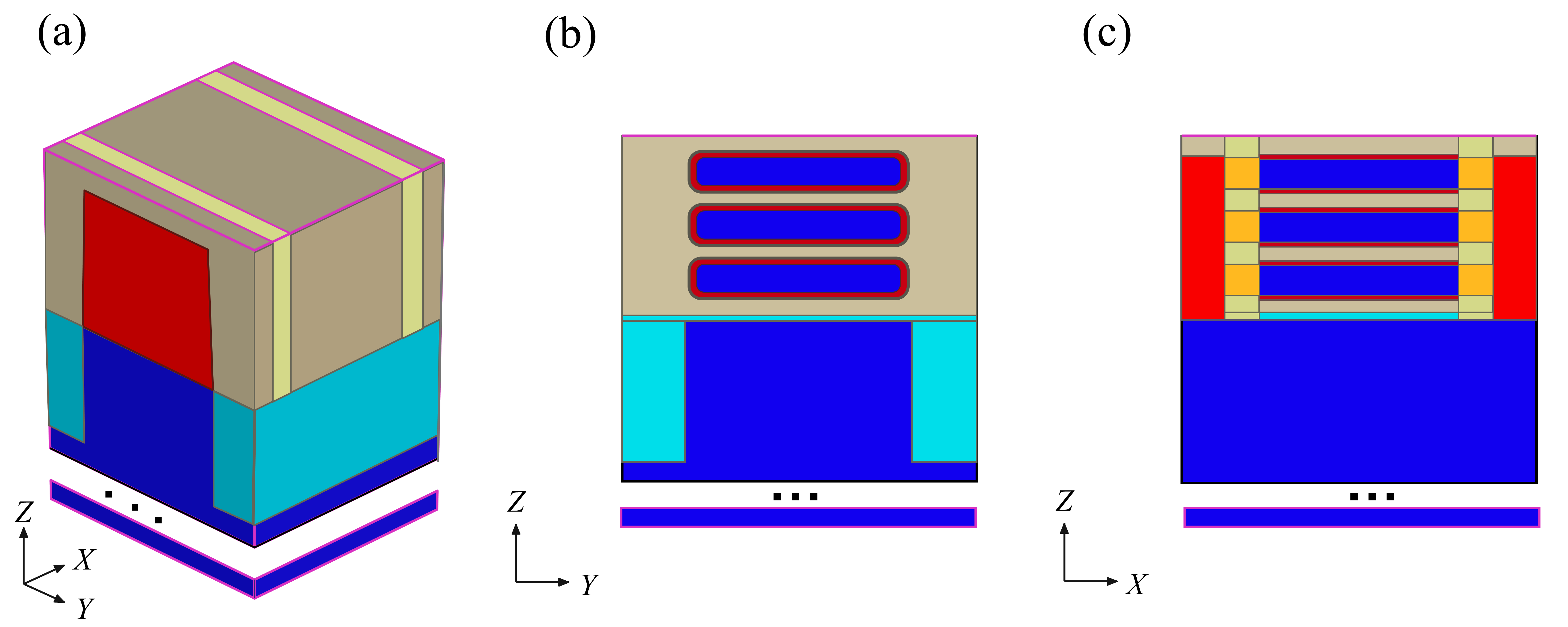}
\caption{3D and cross-sectional views of the 2-nm GAAFET structure
along the $x$--$z$ and $y$--$z$ planes.}
%\TODO{This illustration seems weird, try to make it similar to Fig 5 in Guangxi's DATE paper}}
\label{fig:gaafet_structure}
\end{figure}

\liorlyu{
In this paper, the TCAD simulation results used for GNN
training are generated using the 2-nm GAAFET parameter
ranges from~\cite{AgenticTCAD} and the benchmark
in~\cite{IRDS2024}, as illustrated in
Table~\ref{tab:gaafet_parameters} and Fig.~\ref{fig:gaafet_structure}.
A device configuration is defined by a unique combination
of structural and process parameters, while a bias point
corresponds to a specific pair of terminal voltages
$(V_{\mathrm{GS}},V_{\mathrm{DS}})$.
}

\begin{table}[h]
\centering
\caption{Parameter ranges for the 2-nm GAAFET TCAD simulation.}
\label{tab:gaafet_parameters}
\footnotesize
\setlength{\tabcolsep}{5pt}
\begin{tabular}{lll}
\hline
\textbf{Parameter} & \textbf{Description} & \textbf{Range} \\
\hline
$L_g$ & Gate length & 10--35  \\
$L_{\mathrm{ext}}$ & Extension length & 4--14  \\
$L_{\mathrm{sd}}$ & Source/drain length & 6--16  \\
$W_{\mathrm{ns}}$ & Nanosheet width & 26--34  \\
$T_{\mathrm{ns}}$ & Nanosheet thickness & 4--12  \\
$L_{\mathrm{buf}}$ & Nanosheet buffer length & 2--10  \\
$N_{\mathrm{SD}}$ & Source/drain doping & $6\times10^{19}$--$6\times10^{21}$ \\
$N_{\mathrm{SDE}}$ & Extension doping & $5\times10^{18}$--$5\times10^{20}$ \\
$N_{\mathrm{sub}}$ & Substrate doping & $10^{16}$--$10^{19}$ \\
\hline
\end{tabular}

\vspace{2pt}
\parbox{\columnwidth}{
\footnotesize
\textit{Note:} All lengths are in nm and doping
concentrations are in cm$^{-3}$.
}
\end{table}

\liorlyu{
Following the graph-based device encoding and
relative-position-aware graph attention framework
of~\cite{Fan2025}, each 3D GAAFET is represented
by an unstructured TCAD mesh graph
$\mathcal{G}=(\mathcal{V},\mathcal{E})$.
Nodes encode spatial coordinates, material properties,
doping concentrations, and contact information,
while edges capture relative spatial distances
$\mathbf{e}_{ij}=
[|x_i-x_j|,|y_i-y_j|,|z_i-z_j|]$.
The bias vector
$\mathbf{b}=[V_{\mathrm{GS}},V_{\mathrm{DS}}]$
is projected into a learnable embedding
$\mathbf{h}_b=\mathbf{W}_b\mathbf{b}$
and concatenated with node features.
The resulting GNN representations are then used to predict
terminal electrical characteristics and
electrostatic potentials.}

\liorlyu{
For I--V modeling, the GNN is trained using
a multi-task objective:
}

\begin{equation}
\mathcal{L}_{\mathrm{GNN}}
=
\mathcal{L}_{I_d}
+
\lambda_{gm}\mathcal{L}_{gm}
+
\lambda_{gds}\mathcal{L}_{gds},
\end{equation}

\liorlyu{
where each term denotes an MSE loss, with
$g_m=\partial I_d/\partial V_{\mathrm{GS}}$
and
$g_{ds}=\partial I_d/\partial V_{\mathrm{DS}}$.
For C--V modeling, the same architecture predicts
$C_{\mathrm{gs}}$, $C_{\mathrm{gd}}$,
and $C_{\mathrm{gg}}$.
}

\begin{figure}[t]
    \centering
    \includegraphics[width=\columnwidth]{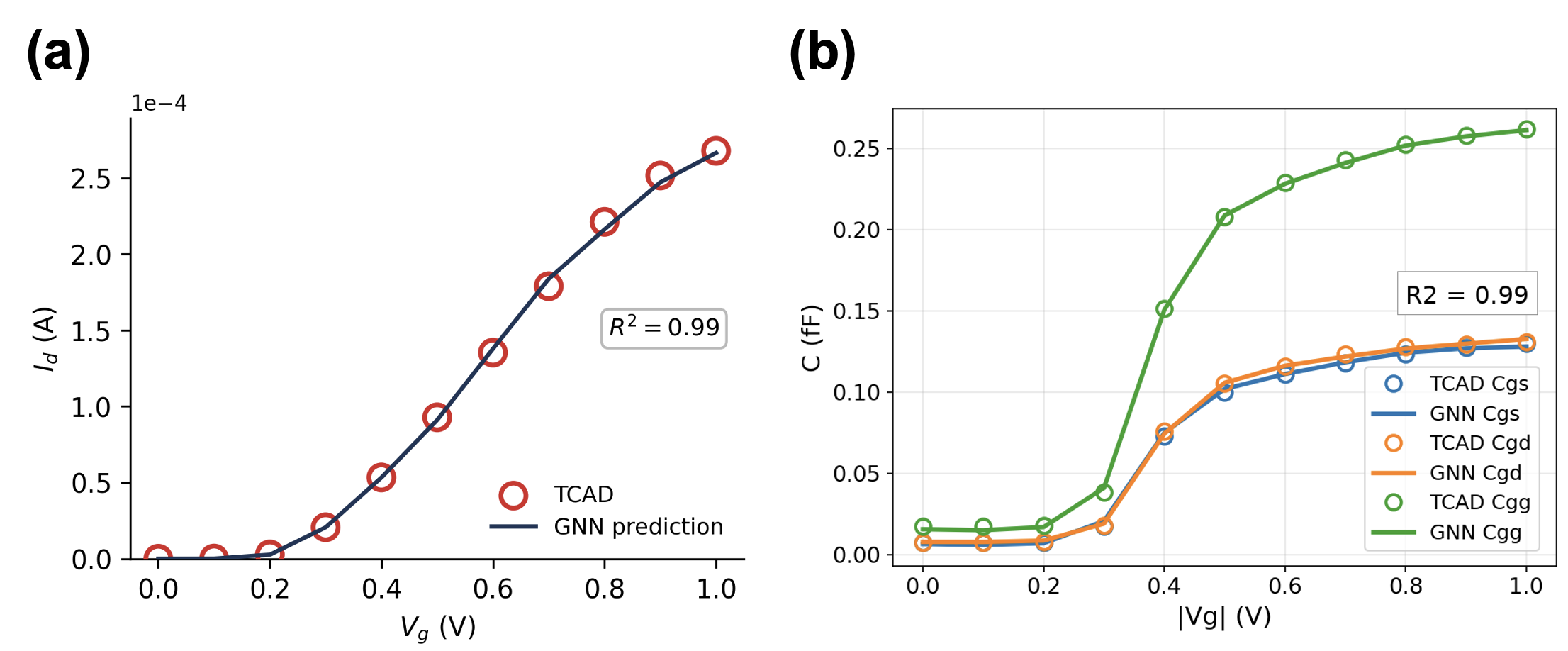}
    \caption{Comparison between GNN predictions and TCAD references for a reliable device:
    (a) $I_d$ and
    (b) $C_{gs}$, $C_{gd}$,
    and $C_{gg}$.}
    \label{fig:gnn_ivcv}
\end{figure}

\begin{figure}[t]
    \centering
    \includegraphics[width=\columnwidth]{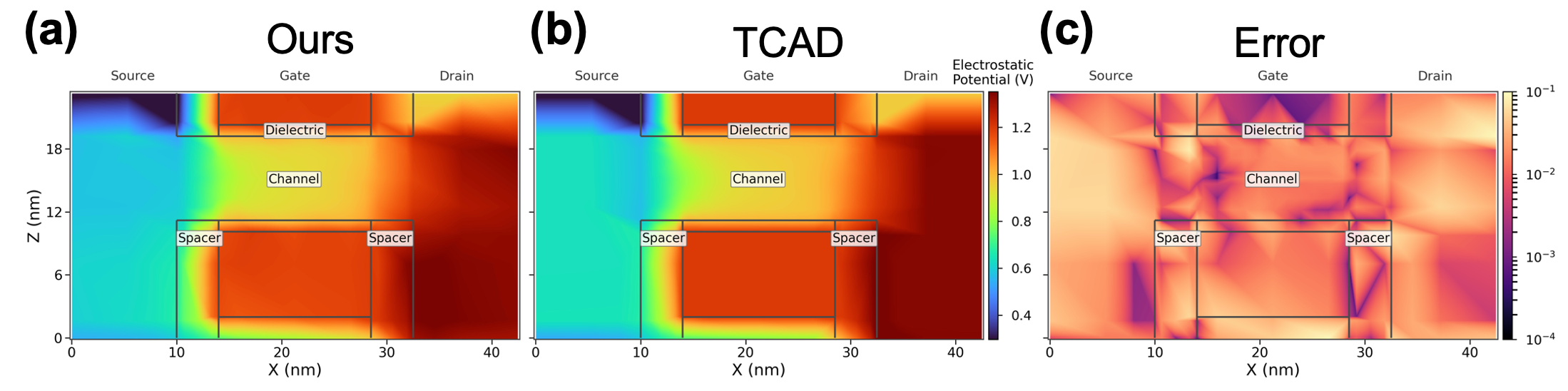}
    \caption{Comparison of electrostatic potential distributions
    for a 2-nm GAAFET:
    (a) GNN prediction,
    (b) TCAD reference, and
    (c) absolute prediction error.}
    \label{fig:potential}
\end{figure}

\liorlyu{
The resulting GNN surrogate models both terminal electrical characteristics and internal potential distributions. As illustrated in Fig.~\ref{fig:gnn_ivcv}, the predicted $I_d$, $C_{gs}$, $C_{gd}$, and $C_{gg}$ closely match the TCAD references. The model also captures spatial potential variations near the channel and source/drain regions, as shown in Fig.~\ref{fig:potential}.
}

\subsection{Conformal Generalized Emulation Regression}

\liorlyu{
To quantify the uncertainty of frozen GNN predictions,
we propose Conformal Generalized Emulation Regression
(CGER), a CP method tailored to TCAD surrogate modeling.}

\begin{figure}
    \centering
    \includegraphics[width=\columnwidth]{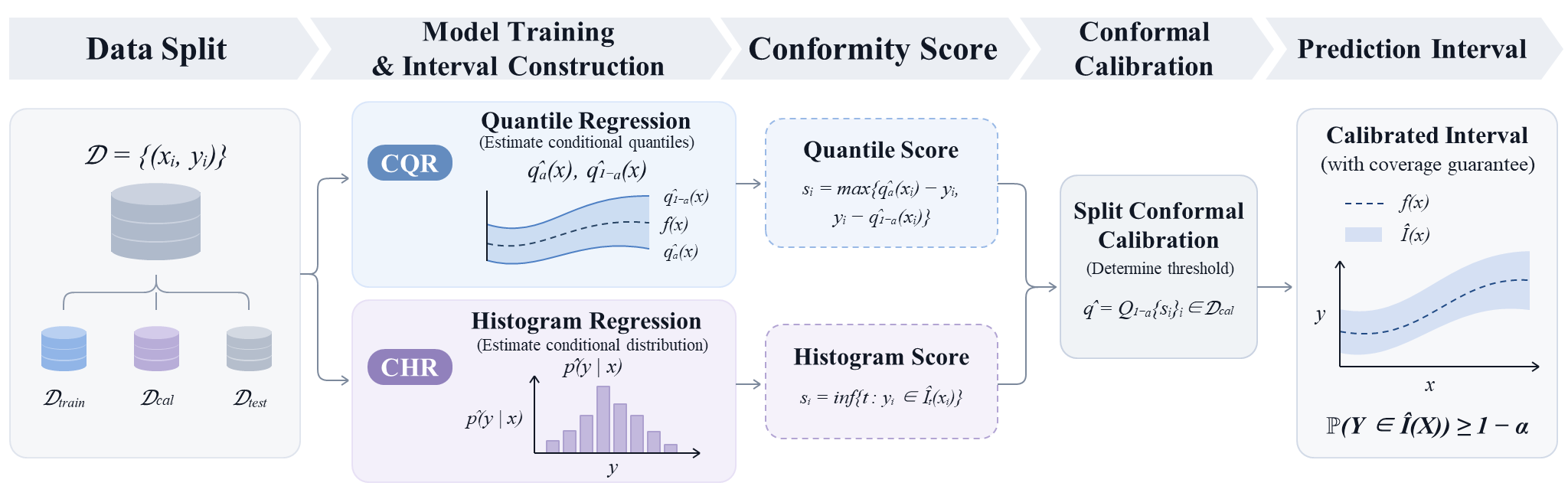}
    \caption{Illustration of CQR and CHR.}
    \label{fig:CP_diagram}
\end{figure}

\begin{figure}[t]
    \centering
    \includegraphics[width=\columnwidth]{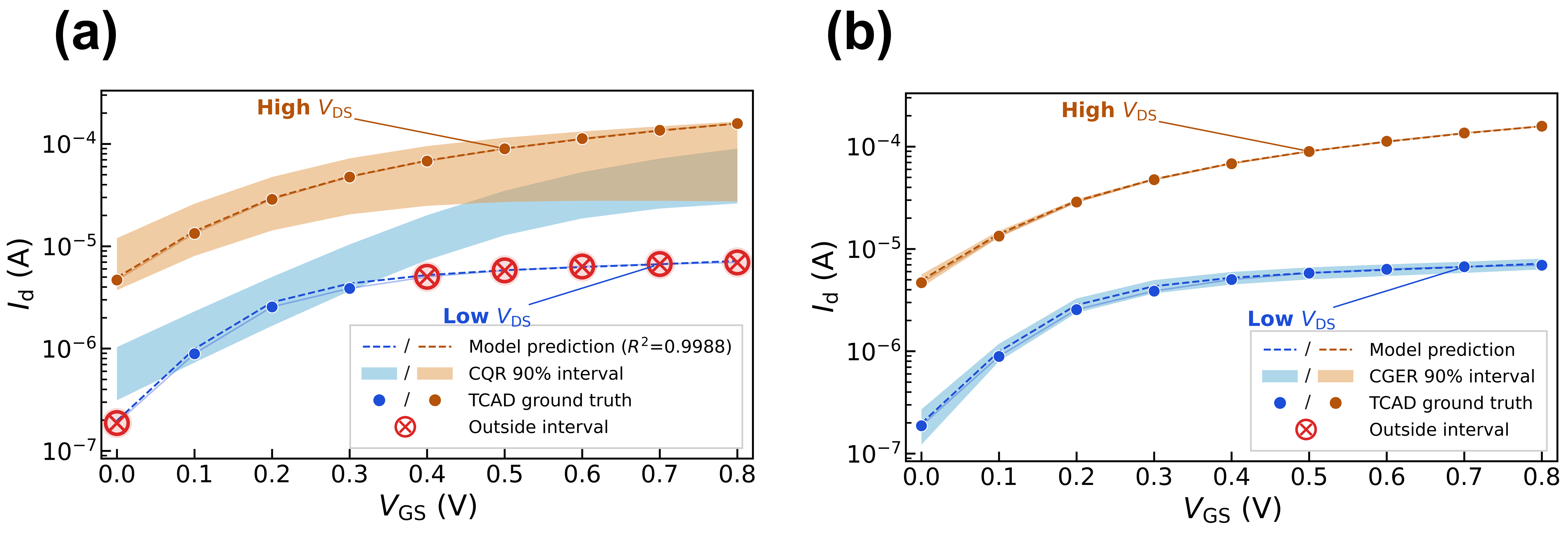}
    \caption{Comparison of uncertainty intervals on the same model: (a) Conventional CP exhibits systematic miscoverage at low $V_{DS}$ despite high prediction accuracy; (b) CGER maintains coverage across the same region.}
    %{\TODO{would be better to put high Vds and low Vds together. Then highlight the global residual guided traditional CP will fail in low Vds region.}}
    \label{fig:failed_CP}
\end{figure}

\liorlyu{
Conventional CP methods face fundamental limitations in our task. Standard Split CP~\cite{Lei2018} constructs constant-width intervals using globally calibrated residuals, failing to accommodate varying current scales. 
More sophisticated methods, such as Conformalized Quantile Regression (CQR)~\cite{Romano2019CQR} and Conformal Histogram Regression (CHR)~\cite{Sesia2021CHR}, which serve as our baselines, rely on conditional quantile estimation and histogram-based distribution estimation, respectively. All these methods apply conformal calibration, as illustrated in Fig.~\ref{fig:CP_diagram}. However, their effectiveness is limited by the highly nonlinear electrical characteristics and multi-order-of-magnitude variations in current values~\cite{Gibbs2025}. Accurately estimating conditional distributions across these regimes is challenging, while global conformal calibration cannot ensure uniform coverage across different bias regions. Consequently, even highly accurate point predictions may exhibit systematic interval miscoverage, particularly at low $V_{DS}$ or high $V_{GS}$, as illustrated in Fig.~\ref{fig:failed_CP}.
}

\liorlyu{
To overcome these limitations, CGER incorporates three key designs.
First, CGER decouples response prediction from uncertainty estimation
by modeling the residuals of the frozen ML model, following
~\cite{Cini2025CoRel}, rather than independently estimating
complex response distributions. 
Second, a relative-error-aware objective balances residual modeling
across different current scales, preventing high-current regions
from dominating uncertainty estimation. Third, a learnable current-dependent dispersion function captures the varying residual magnitudes across operating regimes and normalizes them before conformal calibration.
Together, these designs enable scale-aware uncertainty quantification,
producing informative prediction intervals that account for the
nonlinear and multi-scale nature of electrical characteristics.}

%\liorlyu{For conformal calibration, CP relies on the underlying assumption that training, calibration, and test data follow the same distribution. Therefore, device configuration parameters should be incorporated alongside operating biases $(V_{\mathrm{GS}},V_{\mathrm{DS}})$, allowing the data distribution to be characterized jointly by device configurations and operating biases, rather than by biases alone. Furthermore, all bias points from the same configuration should be assigned to the same subset to prevent data leakage.}

\liorlyu{
We use I--V prediction to illustrate CGER, while
the formulation also applies to other electrical
characteristics, such as $C_{\mathrm{gs}}$ and
$C_{\mathrm{gd}}$. Motivated by \cite{Davidian1987}, we introduce a dispersion function with a Hill-type transition \cite{Goutelle2008} :
}
\begin{equation}
\begin{aligned}
\beta(I) &=
\beta_{\min}+
\frac{\beta_{\max}-\beta_{\min}}
{1+(|I|/I_c)^k},\\
D(I;\boldsymbol{\eta}) &=
\sqrt{
I_{\mathrm{floor}}^2+
I_{\mathrm{ref}}^{2(1-\beta(I))}
|I|^{2\beta(I)}
}.
\end{aligned}
\end{equation}

\liorlyu{
Here, $I_c$ is the characteristic current scale, $k$ controls the transition steepness, and $\beta_{\min}$ and $\beta_{\max}$ are the limiting scaling exponents. $I_{\mathrm{ref}}=\mathrm{median}(|\hat I|)$,
and $I_{\mathrm{floor}}$ is a small constant for
numerical stability. A recommended value is
$I_{\mathrm{floor}}=10^{-12}$ A, accounting for
numerical noise around $10^{-13}$--$10^{-14}$ A
in TCAD simulations at $V_{\mathrm{DS}}=0$.
}

\liorlyu{
The dispersion parameters
$\boldsymbol{\eta}=
(\beta_{\min},\beta_{\max},I_c,k)$
and the scaling parameter $c$
are jointly optimized on a tuning set, rather than being empirically specified. Here, $N_t$ denotes the number of tuning samples, $I_i$ and $\hat I_i$ are the TCAD reference and GNN prediction for sample $i$, respectively, and $\alpha$ is the target miscoverage rate:
}

\begin{equation}
\mathcal{L}_{\mathrm{CGER}}(\boldsymbol{\eta},c)
=
\frac{1}{N_t}
\sum_{i=1}^{N_t}
\rho_{1-\alpha}
\left(
\frac{
|I_i-\hat I_i|-cD(\hat I_i;\boldsymbol{\eta})
}{
\sqrt{\hat I_i^2+I_{\mathrm{floor}}^2}
}
\right),
\end{equation}

\liorlyu{
where $\rho_{\tau}(u)=u(\tau-\mathbf{1}[u<0])$ is the pinball loss, $\tau=1-\alpha$ is the target coverage (e.g. $\alpha=0.1$ and $\tau=0.9$), $u$ is the normalized residual deviation, and $\mathbf{1}[\cdot]$ is the indicator function.}

\liorlyu{Fig. 8 illustrates the residual distributions before and after CGER normalization. The original residuals exhibit strong scale dependence, whereas CGER normalization produces a more consistent residual distribution.}

\liorlyu{After optimization, nonconformity scores and the conformal quantile are computed following~\cite{Papadopoulos2011} on an independent calibration set with $N_c$ samples:}

\begin{equation}
\begin{aligned}
s_i &=
\frac{|I_i-\hat I_i|}
{D(\hat I_i;\boldsymbol{\eta})},\\
q &= \mathrm{Quantile}_{
\lceil(N_c+1)(1-\alpha)\rceil}
\left(\{s_i\}_{i=1}^{N_c}\right).
\end{aligned}
\end{equation}

\liorlyu{
The prediction interval is then constructed as
}

\begin{equation}
\mathcal{C}(\hat I)=
\left[
\max\left(0,\hat I-qD(\hat I;\boldsymbol{\eta})\right),
\hat I+qD(\hat I;\boldsymbol{\eta})
\right].
\end{equation}

\begin{figure}[t]
    \centering
    \includegraphics[width=\columnwidth]{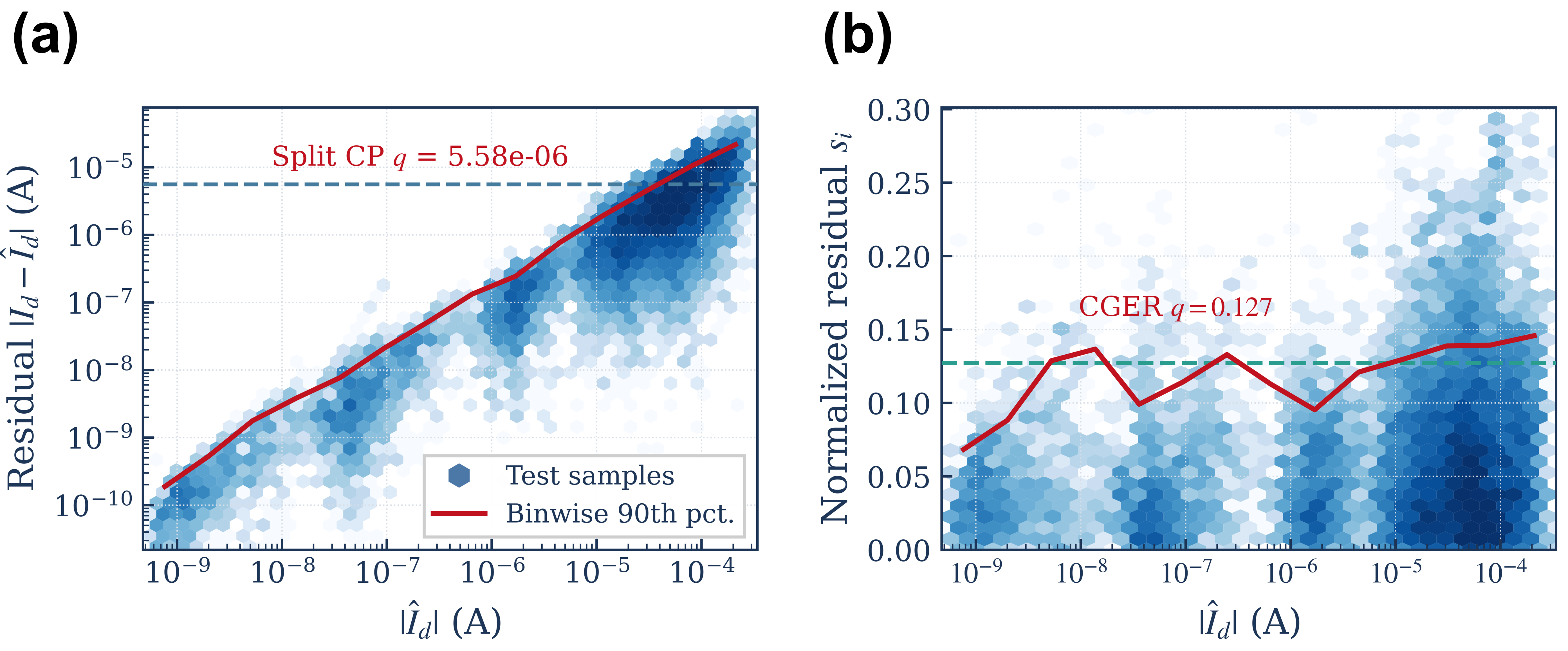}
     \caption{Residual distributions before and after CGER normalization:(a) original prediction residuals and (b) CGER normalized residuals. Blue points represent sample distributions, with darker colors indicating higher sample density.}
    \label{fig:cger_residual}
\end{figure}

\begin{figure}[t]
    \centering
    \includegraphics[width=\columnwidth]{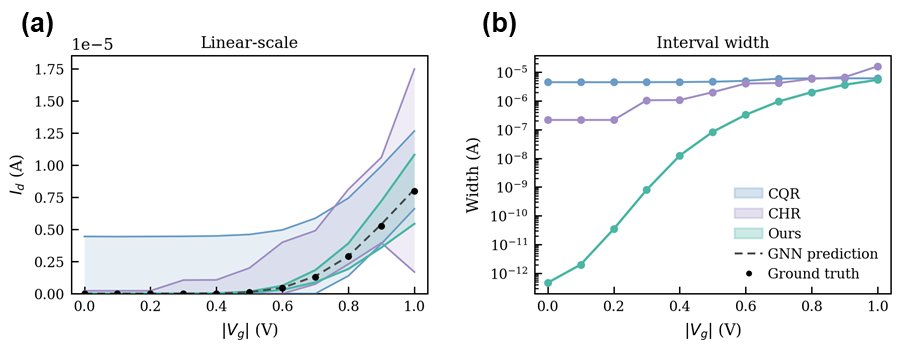}
    \caption{Comparison of CP intervals
    for $I_d$:
    (a) prediction intervals;(b) interval width versus $V_g$. TCAD ground truths
    are shown for reference.}
    \label{fig:cp_id}
\end{figure}

\begin{figure}[t]
    \centering
    \includegraphics[width=\columnwidth]{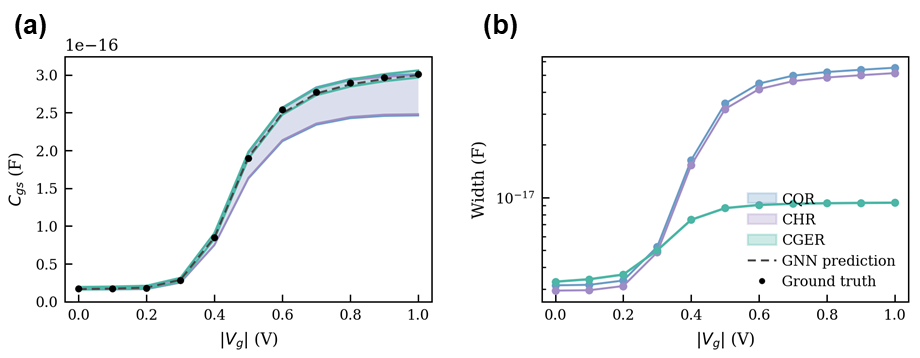}
    \caption{Comparison of CP intervals
    for $C_{gs}$: 
    (a)prediction intervals; (b) interval width versus $V_g$. TCAD ground truths
    are shown for reference.}
    \label{fig:cp_cg}
\end{figure}

\liorlyu{
Fig.~\ref{fig:cp_id} and Fig.~\ref{fig:cp_cg} compare the prediction intervals generated by CGER, CQR, and CHR, with CQR and CHR trained on prediction residuals following~\cite{Cini2025CoRel} for fair comparison. CGER produces narrower intervals across a broad range of $V_g$, where conventional methods tend to generate unnecessarily wide intervals. This demonstrates the ability of CGER to provide more informative uncertainty estimates while maintaining the target coverage.
}
\subsection{Reliability Estimation and Recovery}

\liorlyu{
Conventional CP methods usually assess model confidence
based on the absolute width of prediction intervals~\cite{Romano2019CQR}
(e.g., in amperes).
However, this criterion is unsuitable for our task
due to substantial variations in current scales
and electrical characteristics across devices.
We therefore introduce a set of features for
estimating configurations' reliability.
The GNN surrogate and CGER remain frozen throughout
this stage.}

\liorlyu{
Deployment relies solely on device parameters, surrogate predictions, and CP intervals, without requiring TCAD values or CP coverage. In this stage, TCAD values are only available for labeling and training on separate training and calibration sets, while test-set TCAD truths are reserved exclusively for validation in the end. For each configuration
$\kappa$, we construct three groups of features:
process-space proximity ($S_{\kappa}$), interval uncertainty ($W_{\kappa}$),
and response statistics ($R_{\kappa}$):}

\begin{equation}
\begin{aligned}
S_{\kappa} &= -\frac{1}{m}\sum_{\kappa'\in\mathcal N_m(\kappa)}
\|\widetilde{\mathbf d}_{\kappa}-
\widetilde{\mathbf d}_{\kappa'}\|_2,\\
w_{\kappa i} &= \frac{U_{\kappa i}-L_{\kappa i}}
{\sqrt{\hat I_{\kappa i}^{\,2}+I_{\mathrm{floor}}^2}},\qquad
W_{\kappa}=\frac{1}{|\mathcal B_{\kappa}|}\sum_{i\in\mathcal B_{\kappa}}w_{\kappa i},\\
R_{\kappa} &= \left(\operatorname{Mean}(\hat{\mathbf y}_{\kappa}),
\operatorname{Std}(\hat{\mathbf y}_{\kappa})\right).
\end{aligned}
\end{equation}

\liorlyu{
Here, $\mathcal N_m(\kappa)$ denotes the $m$ nearest reliable configurations in the training set (with $m=5$ in this work),
$\widetilde{\mathbf d}_{\kappa}$ denotes the normalized device-parameter vector,
and $\mathcal B_{\kappa}$ contains all bias points for $\kappa$. $L_{\kappa i}$ and $U_{\kappa i}$ are the interval bounds, and $\hat{\mathbf y}_{\kappa}$ collects predicted responses across these biases. The resulting feature vector
$\mathbf X_{\kappa}=(S_{\kappa},W_{\kappa},R_{\kappa})$ is used to estimate reliability through
a regularized logistic regression model:
}

\begin{equation}
\begin{gathered}
\pi_{\kappa}=\sigma\left(\hat a+
\hat{\boldsymbol\gamma}^{\top}
(\mathbf X_{\kappa}-\boldsymbol\mu_X)\right),\\
(\hat a,\hat{\boldsymbol\gamma})=
\arg\min_{a,\boldsymbol\gamma}
\left[\mathcal L_{\mathrm{fit}}+
\frac{\lambda_{\mathrm{reg}}}{2n}
\|\boldsymbol\gamma\|_2^2\right].
\end{gathered}
\end{equation}

\liorlyu{
Here, $\pi_{\kappa}$ is the reliability score for each
configuration, $\sigma$ is the sigmoid function,
$\mathcal L_{\mathrm{fit}}$ is the weighted logistic loss,
$\boldsymbol\mu_X$ is the training feature mean,
$n$ is the number of training configurations,
and $\lambda_{\mathrm{reg}}$ controls regularization.
The reliability thresholds are optimized on the
calibration set to maximize the separation between
reliable and unreliable configurations in terms of
prediction error and CP coverage.
The resulting score thresholds are
}

\begin{equation}
\begin{aligned}
\tau_{\mathrm{lo}} &=
Q_{p_{\mathrm{lo}}^\star}(\pi),\\
\tau_{\mathrm{hi}} &= \max\{
Q_{p_{\mathrm{hi}}^\star}(\pi),\tau_{\mathrm{PR}}\},
\end{aligned}
\end{equation}

\liorlyu{
where $\pi$ denotes the calibration-set reliability
scores, $p_{\mathrm{lo}}^\star$ and
$p_{\mathrm{hi}}^\star$ are the optimized quantile
levels, and $\tau_{\mathrm{PR}}$ balances precision
and recall.
Configurations are classified as Unreliable,
Acceptable, or Reliable for scores below
$\tau_{\mathrm{lo}}$, between the two thresholds,
or above $\tau_{\mathrm{hi}}$, respectively.
}

\begin{figure}[t]
    \centering
    \includegraphics[width=\columnwidth]{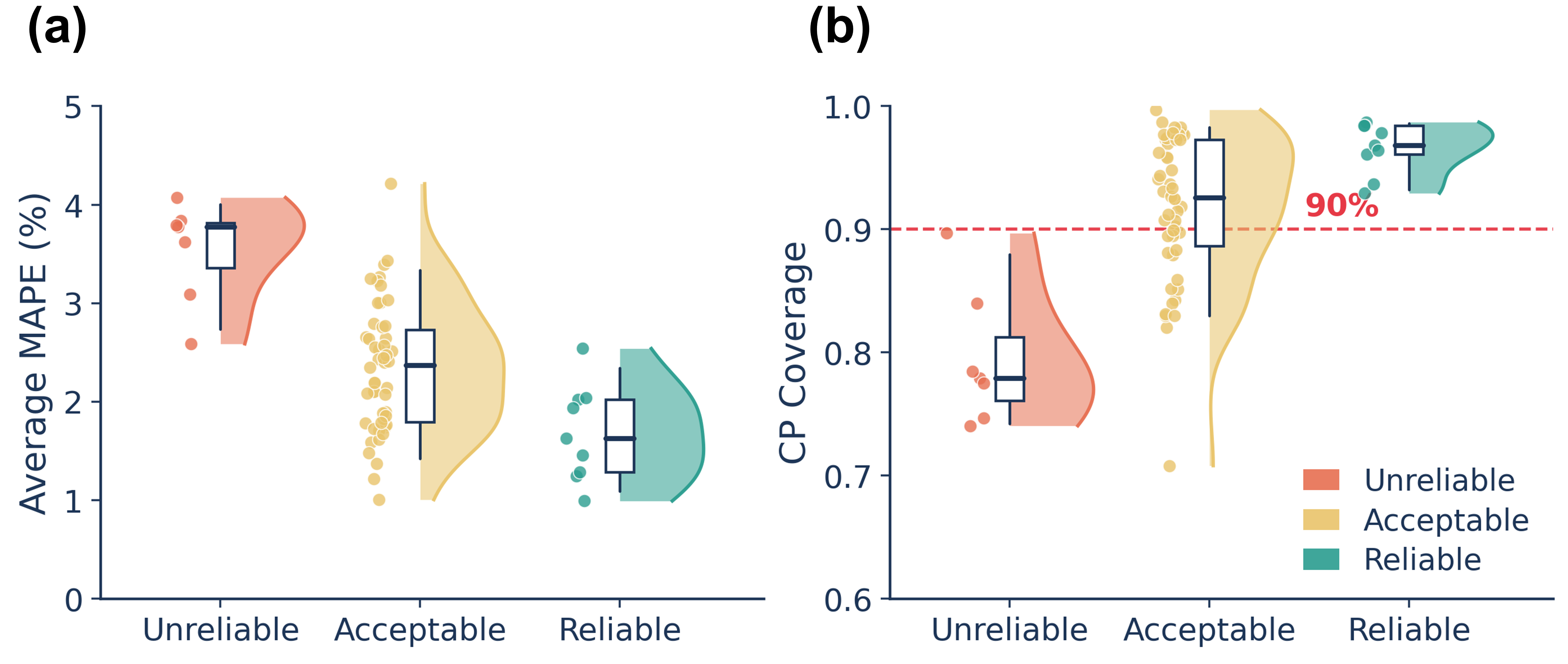}
    \caption{Reliability assessment
    for Reliable, Acceptable, and Unreliable configurations:
    (a) MAPE,
    (b) CP coverage.}
    %The dashed horizontal line in (b) indicates the nominal 90\% coverage level.}
    \label{fig:config_reliability}
\end{figure}

\liorlyu{
To validate the proposed reliability assessment, we evaluate its performance on an independent test set. Fig.~\ref{fig:config_reliability} presents the distributions of prediction MAPE and CP coverage for configurations classified as Reliable, Acceptable, or Unreliable. Reliable configurations exhibit more concentrated prediction errors and consistently high interval coverage, whereas unreliable configurations show greater error variability and a wider range of coverage values. This demonstrates that configuration reliability can be assessed at deployment without requiring posterior TCAD ground truths.}

\liorlyu{
In this paper, we define truly reliable configurations as those satisfying both MAPE and coverage criteria, with the same criteria applied to all CP methods for fair comparison. These thresholds are flexible and can be adjusted as needed to balance reliability and efficiency. Stricter criteria, i.e., lower allowable MAPE and higher required coverage, reduce the number of configurations deemed reliable, leading to more frequent TCAD simulations but higher reliability. Conversely, relaxed criteria allow greater surrogate reuse and improve efficiency, but increase the risk of misclassifying unreliable configurations as reliable.}

\begin{figure}[t]
    \centering
    \includegraphics[width=\linewidth]{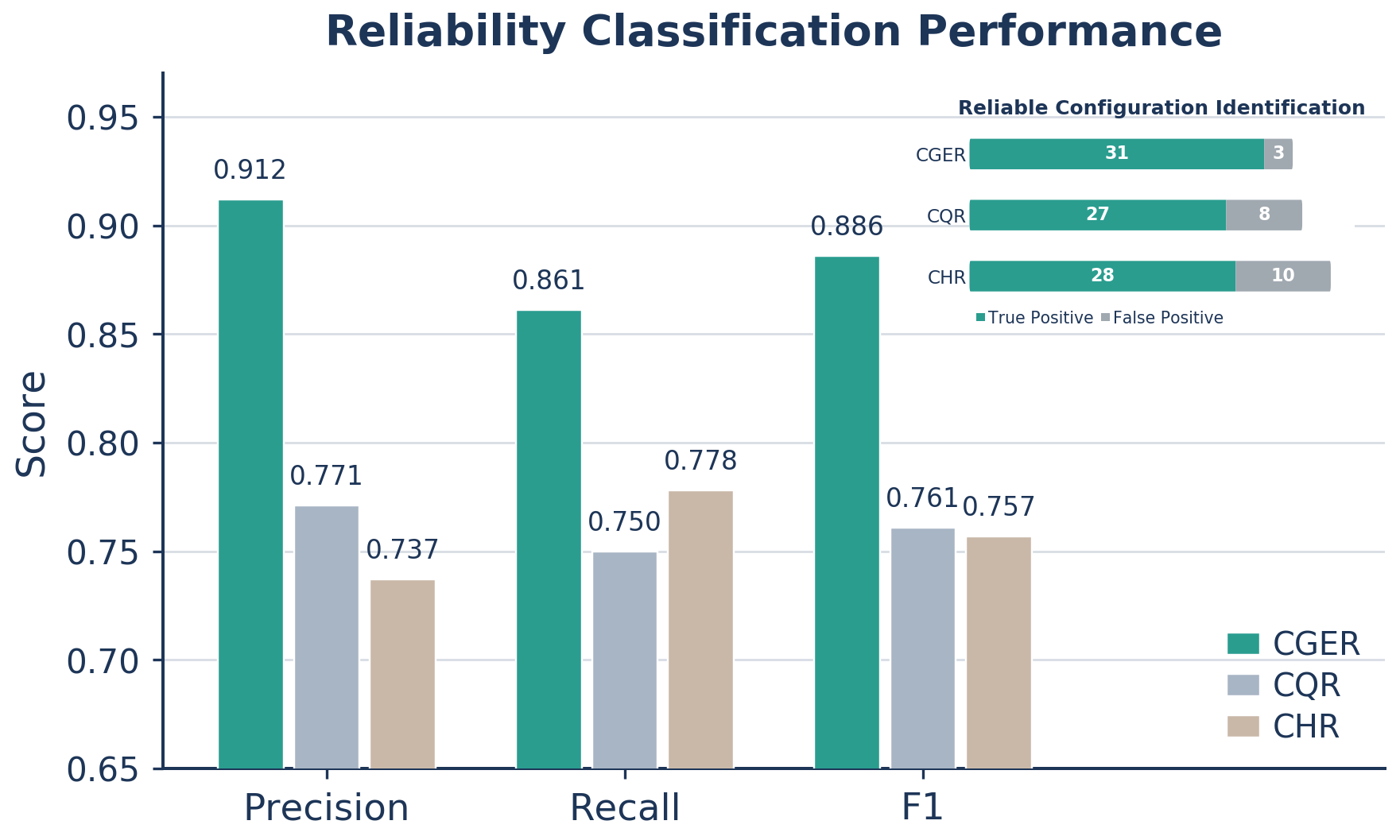}
    \caption{Reliability classification performance of CGER, CQR, and CHR, together with the numbers of true and false positive configurations.}
    \label{fig:reliability_classification}
\end{figure}

\liorlyu{We evaluate classification performance by comparing the predicted reliability labels against the ground-truth labels derived from TCAD simulations. Fig.~\ref{fig:reliability_classification} presents the resulting classification performance. CGER achieves the highest precision (0.912), recall (0.861), and F1-score (0.886), identifying 31 truly reliable configurations with only 3 false positives.
}

\liorlyu{
Reliable configurations proceed directly to compact
modeling, while acceptable and unreliable configurations
trigger sparse TCAD recovery with different sampling
budgets. Following~\cite{Klemme2020}, we exclude
near-zero drain-bias regions to avoid numerical noise.
The remaining bias domain
$\mathcal{B}_{\kappa}^{\mathrm{valid}}$
is divided into physical regions $\{\Omega_{\nu}\}$.
Using the relative interval width $w_{\kappa i}$
defined above, we first select the most uncertain
point in each region, then allocate the remaining
budget based on uncertainty and spatial separation:
}

\begin{equation}
\begin{aligned}
i_{\nu}^* &=
\underset{i\in\Omega_{\nu}\cap
\mathcal{B}_{\kappa}^{\mathrm{valid}}}
{\arg\max}\;w_{\kappa i},\\
i^* &=
\underset{i\in
\mathcal{B}_{\kappa}^{\mathrm{valid}}
\setminus\mathcal{S}_{\kappa}}
{\arg\max}
\left[
w_{\kappa i}
\min_{j\in\mathcal{S}_{\kappa}}
\|\mathbf{v}_i-\mathbf{v}_j\|_2
\right].
\end{aligned}
\end{equation}

\begin{figure}[t]
    \centering
    \includegraphics[width=0.9\columnwidth]{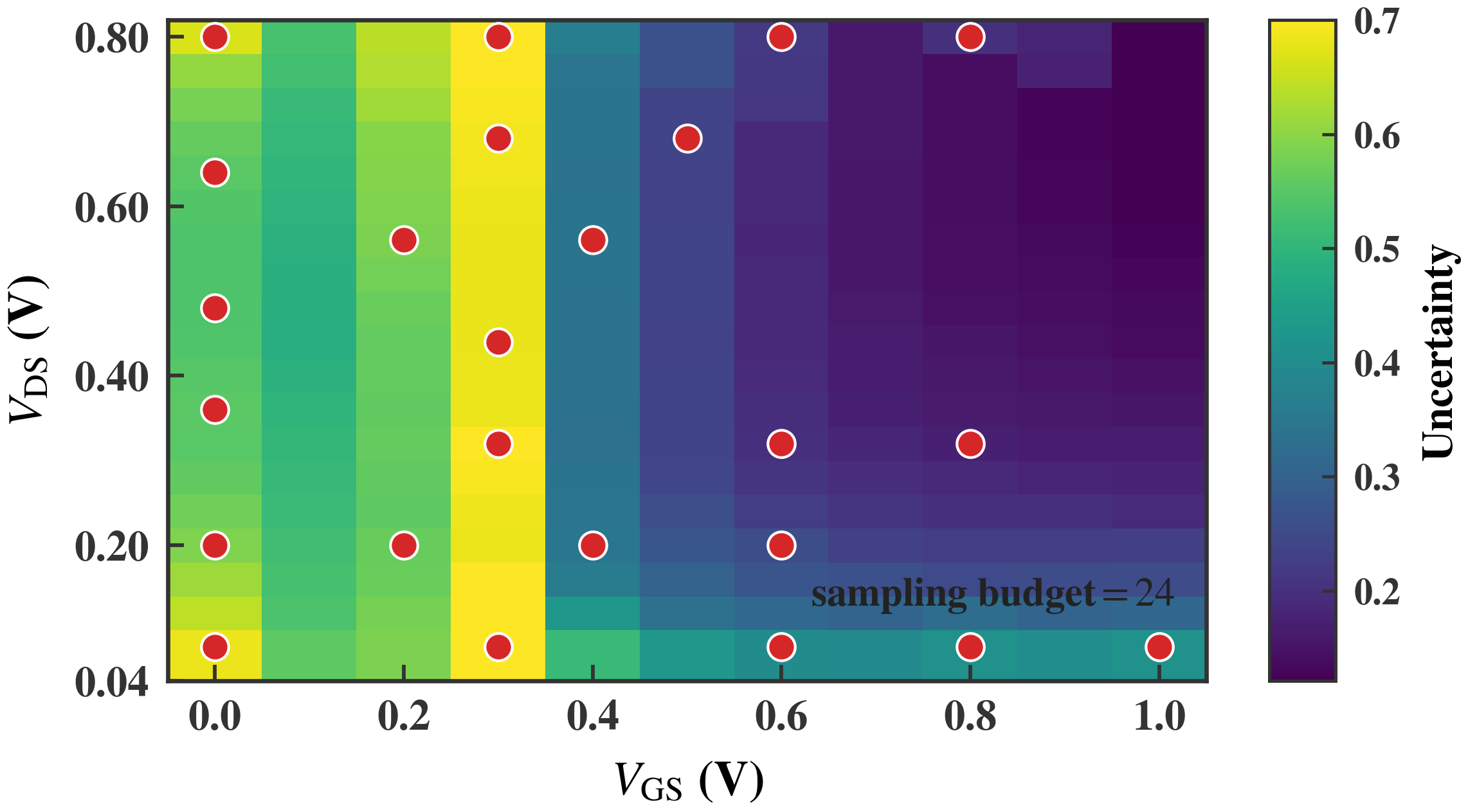}
    \caption{Uncertainty-guided TCAD sampling in the bias space. Red markers indicate selected sampling points.}
    \label{fig:uncertainty_sampling}
\end{figure}

\liorlyu{
Here, $\mathbf{v}_i=
(V_{\mathrm{GS},i},V_{\mathrm{DS},i})$
is the bias coordinate, and $\mathcal{S}_{\kappa}$
is the set of selected points, as illustrated in Fig.~\ref{fig:uncertainty_sampling}.}
\liorlyu{
The selected sparse TCAD samples are then used to fit
a Gaussian process (GP) to logarithmic current
residuals for recovery:
}

\begin{equation}
\begin{aligned}
r_i &=
\log\frac{\max(I_i,I_{\mathrm{floor}})}
{\max(\hat I_i,I_{\mathrm{floor}})},\\
r(\mathbf{v}) &\sim
\mathcal{GP}\left(
0,\,
k_{\mathrm{Mat\acute ern}}(\mathbf{v},\mathbf{v}';\ell)
+\sigma_n^2\delta_{\mathbf{v}\mathbf{v}'}
\right).
\end{aligned}
\end{equation}

\liorlyu{
The isotropic Mat\'ern kernel models spatial residual
correlations, where $\ell$ is the kernel length scale, $\sigma_n^2$ is the observation noise variance, and $\delta_{\mathbf v\mathbf v'}$ is the Kronecker delta. The recovered current is
}

\begin{equation}
\hat I_{\mathrm{rec}}(\mathbf{v}) =
\exp\left[
\log\max(\hat I(\mathbf{v}),I_{\mathrm{floor}})
+
\mu_{\mathrm{GP}}(\mathbf{v})
\right],
\end{equation}

\begin{figure}[t]
    \centering
    \includegraphics[width=0.85\columnwidth]{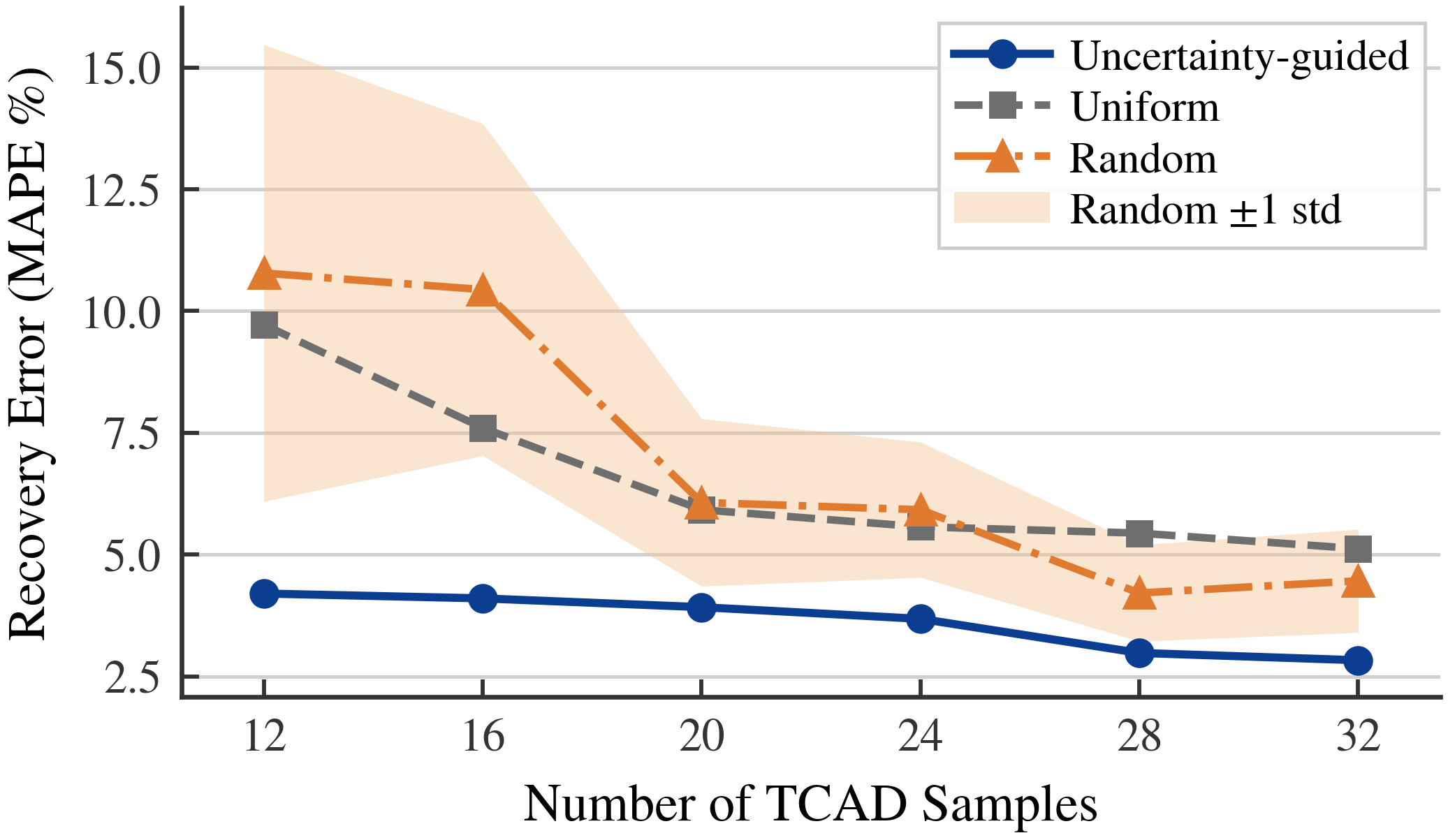}
    \caption{Recovery error versus the number of TCAD
    samples for uncertainty-guided, uniform, and random
    sampling.}
    \label{fig:sampling_budget}
\end{figure}

\begin{figure}[h]
    \centering
    \includegraphics[width=\columnwidth]{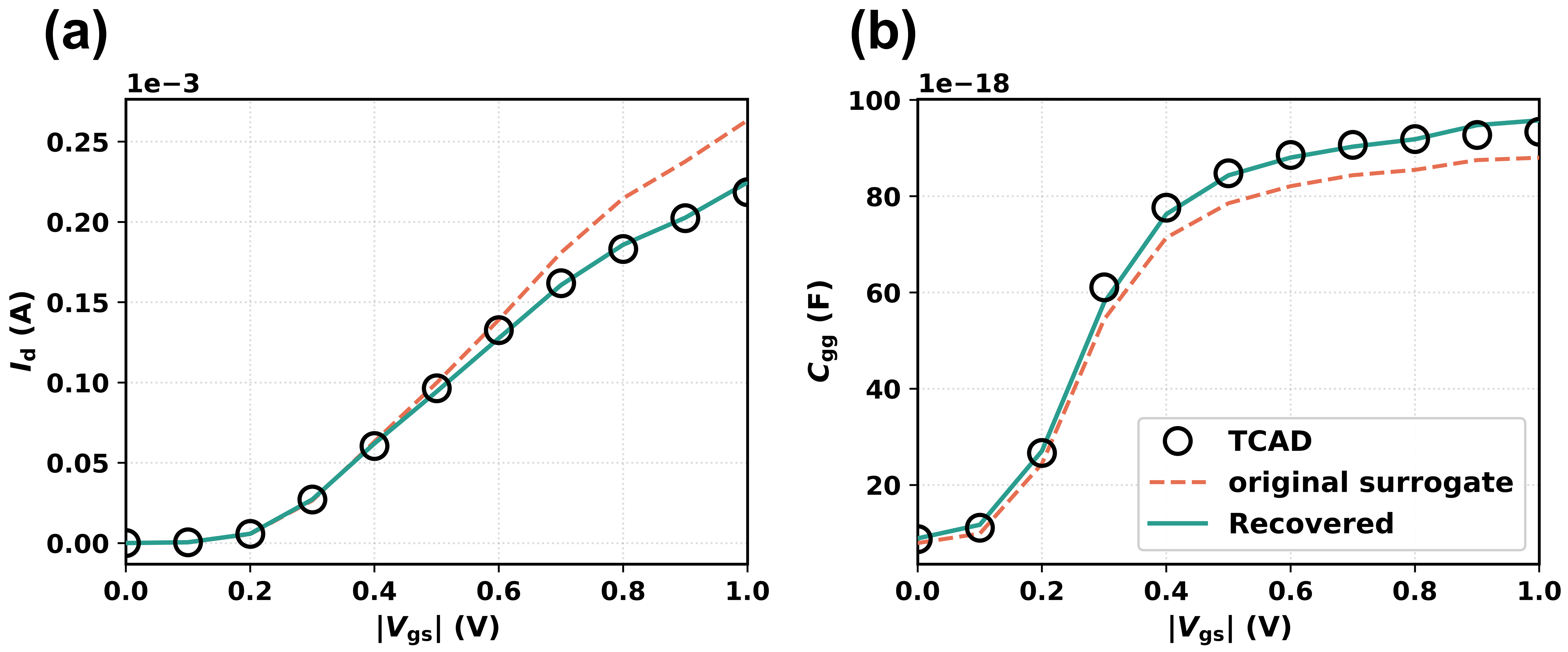}
    \caption{Recovery of electrical characteristics
    for an unreliable device, \LLS{where dots are TCAD results, dashed lines are unreliable predictions and solid-lines are recovered results}:
    \LLS{(a) $I_d$-$V_{gs}$,
    (b) $C_{gg}$-$V_{gs}$.}}
    \label{fig:recovery_ivcv}
\end{figure}

\liorlyu{
where $\mu_{\mathrm{GP}}$ is the GP posterior mean.
Recovery requires neither GNN retraining nor CGER
recalibration, and the recovered characteristics
are used for NCM and circuit-level DTCO evaluation.}
\liorlyu{Fig.~\ref{fig:recovery_ivcv} demonstrates the effectiveness of sparse recovery for an unreliable configuration. While the original GNN predictions exhibit substantial deviations, the recovered characteristics closely match the TCAD references. Fig.~\ref{fig:sampling_budget} further compares different sampling strategies under varying TCAD sampling budgets. Uncertainty-guided sampling consistently achieves lower recovery errors than uniform and random sampling, demonstrating its effectiveness in selecting informative bias points.
}

%%%%%%%%%%%%%%%%%%%%%%%%%%%%%%%%%%%%%%%%%%%%%%%%%%%%
\section{End-to-End DTCO Validation}
\label{subsec:dtco_validation}

\liorlyu{
We evaluate the proposed framework using real
DTCO traces from AgenticTCAD~\cite{AgenticTCAD}, with five iterations considered for each trajectory. All experiments are conducted on a workstation equipped with two Intel Xeon Platinum 8375C CPUs (64 physical cores in total) and an NVIDIA RTX A6000 GPU. TCAD simulations are executed on CPUs, with N/P
I--V and C--V simulations running in parallel using 16 cores per task. A Python-based workflow orchestrates the computational stages sequentially.
Simulation settings follow \cite{Yang2024ANN},
and all device characteristics, including TCAD
references and GNN predictions, are evaluated in HSPICE
using the same compact modeling in ~\cite{Tung2024SPICE} and
SPICE netlists in \cite{Ma2025CellLibrary}.
}

\begin{figure}[t]
    \centering
    \includegraphics[width=\columnwidth]{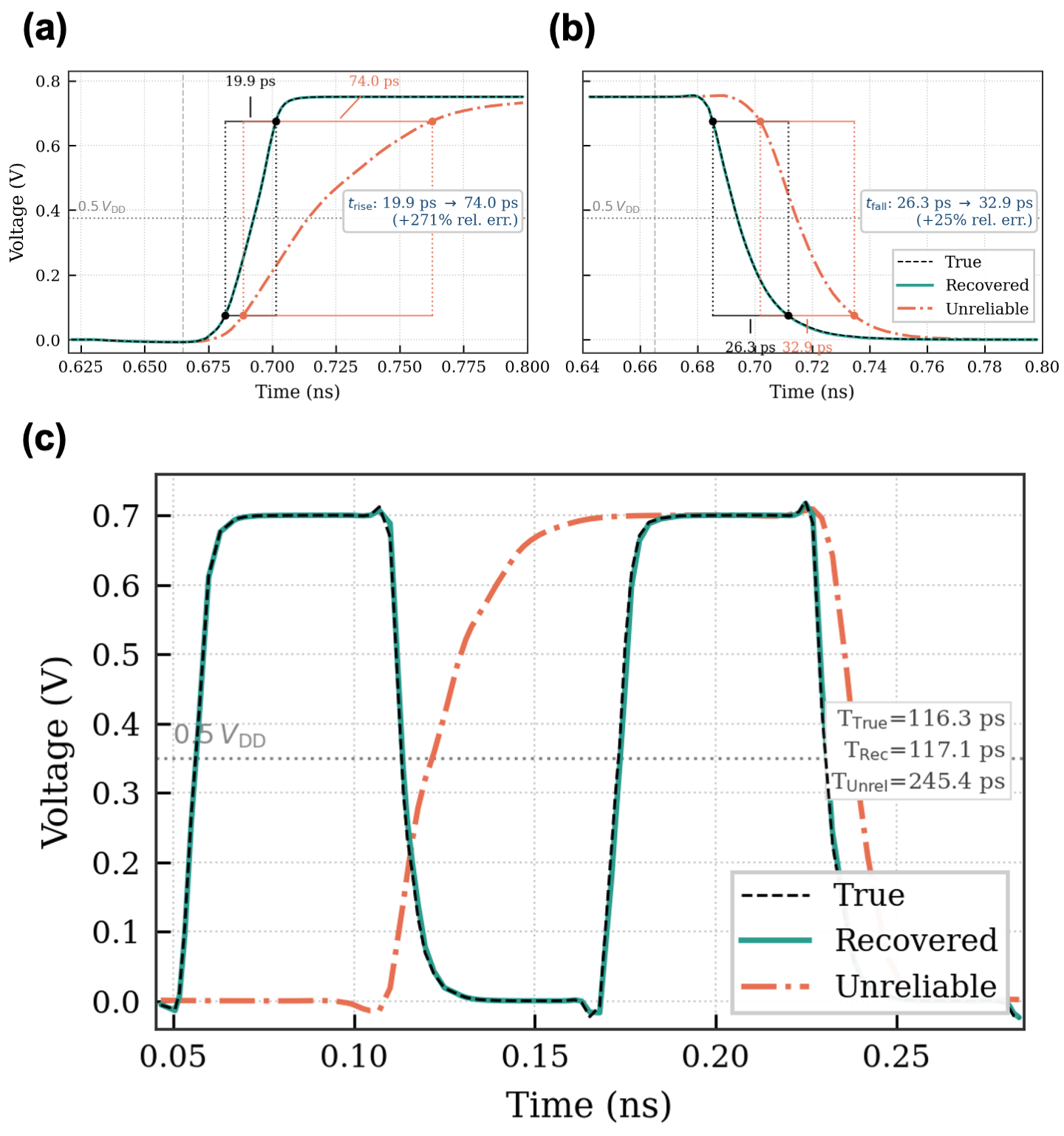}
    \caption{Simulation results of
    the proposed framework.
    (a) NAND gate, (b) OR gate, and
    (c) 11-stage RO.
    The recovered models closely reproduce
    the TCAD-based reference waveforms,
    whereas the unreliable models exhibit
    noticeable switching deviations.} 
    \label{fig:circuit_transient}
\end{figure}

\liorlyu{
We use an unreliable configuration to demonstrate circuit-level simulations and sparse recovery performance.
Fig.~\ref{fig:circuit_transient} presents the transient responses of 2 representative standard cells and an 11-stage RO. The original model exhibits noticeable waveform deviations from the TCAD-based reference. After sparse sampling guided by uncertainty and recovery, the simulated responses closely match the reference waveforms, demonstrating the effectiveness of the proposed method in restoring circuit-level accuracy.
}
\liorlyu{ We also quantify circuit-level accuracy using 6 standard cells: AND, NAND, NOR, OR, XOR, and XNOR. Table~\ref{tab:cell_validation} reports the relative errors in delay and power against TCAD-based references. For a reliable device, direct surrogate predictions achieve close agreement with the reference results. In contrast, an unreliable device exhibits substantial errors before recovery, and reduced error after recovery.}

\begin{figure}[t]
    \centering
    \includegraphics[width=\columnwidth]{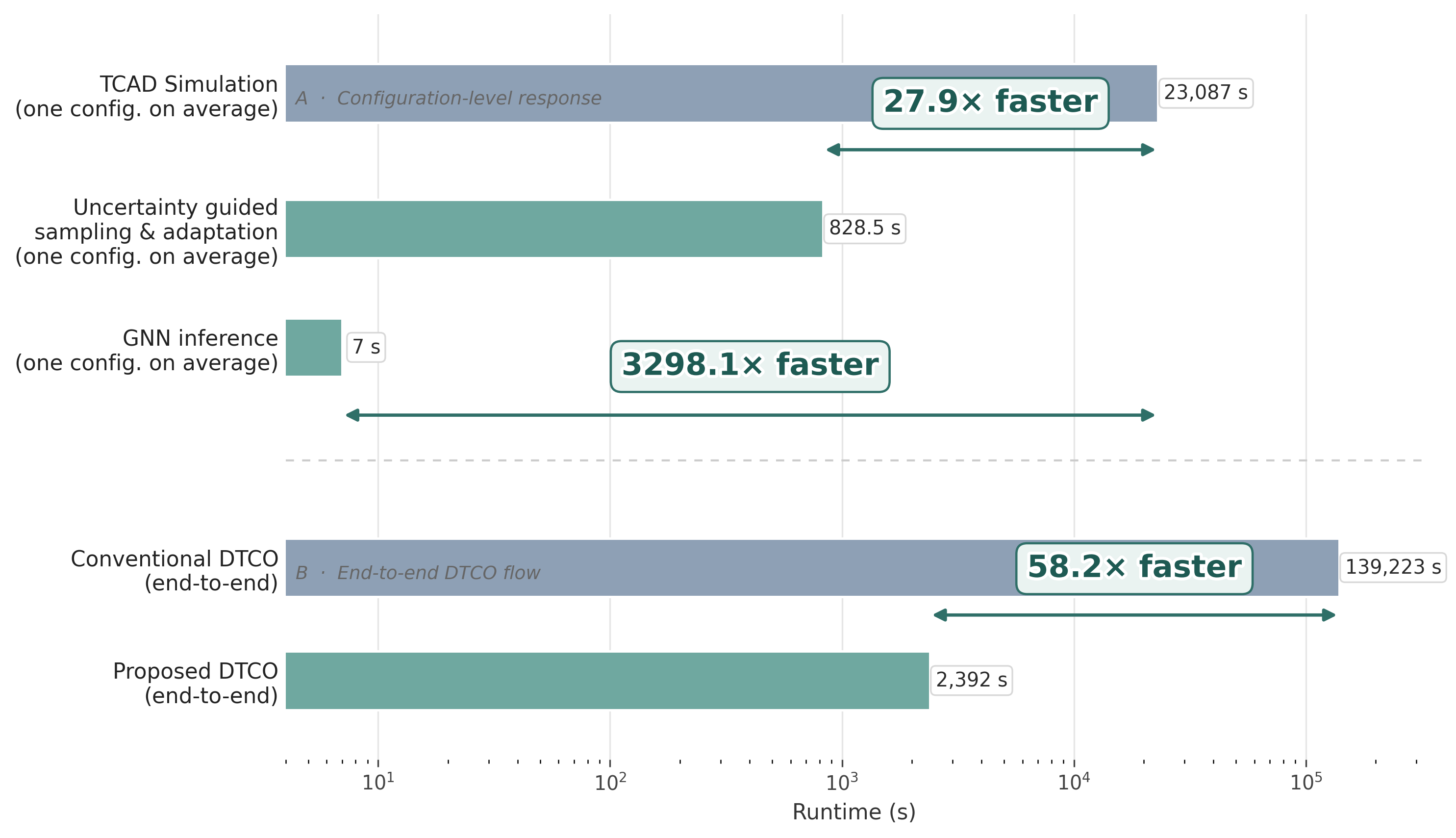}
    \caption{Computational efficiency comparison.
    (a) Runtime of TCAD simulation, uncertainty-guided sampling and prediction refinement, and GNN inference, achieving 27.9$\times$ and 3298.1$\times$ speedups, respectively; (b) End-to-end DTCO runtime, demonstrating a 58.2$\times$
    speedup over the conventional workflow.}
    \label{fig:dtco_speedup}
\end{figure}

\liorlyu{
We further evaluate the computational efficiency
of the proposed framework, as shown in
Fig.~\ref{fig:dtco_speedup}.
For a single configuration, conventional TCAD
simulation requires 23,087~s on average,
whereas GNN inference takes only 7~s,
achieving a 3298.1$\times$ speedup.
For unreliable configurations, uncertainty-guided
sampling and prediction refinement require
828.5~s on average, remaining 27.9$\times$
faster than full TCAD simulation.
For an end-to-end DTCO trace, the proposed framework
reduces the average total runtime from 139,223~s
to 2,392~s, achieving a 58.2$\times$ speedup.
}

\begin{table}[t]
\centering
\caption{Circuit simulation results of reliable and
unreliable configurations in HSPICE.}
\label{tab:cell_validation}
\footnotesize
\setlength{\tabcolsep}{3pt}
\renewcommand{\arraystretch}{1.08}
\begin{tabular}{lccc@{\hspace{2pt}\vrule width 0.4pt\hspace{2pt}}ccc}
\toprule
\multirow{2}{*}[3pt]{\centering Cell}
& \multicolumn{3}{c@{\hspace{2pt}\vrule width 0.4pt\hspace{2pt}}}{Delay (ps)}
& \multicolumn{3}{c}{Power ($\mu$W)} \\
\midrule

\multicolumn{7}{l}{\textbf{Reliable}} \\
\midrule
& \multicolumn{2}{c}{GNN}
& True
& \multicolumn{2}{c}{GNN}
& True \\
\cmidrule(r){2-4}\cmidrule(l){5-7}

AND
& \multicolumn{2}{c}{\shortstack{180.46\\(0.62\%)}}
& 179.35
& \multicolumn{2}{c}{\shortstack{1.033\\(1.80\%)}}
& 1.015 \\

NAND
& \multicolumn{2}{c}{\shortstack{169.92\\(0.39\%)}}
& 169.26
& \multicolumn{2}{c}{\shortstack{1.764\\(0.01\%)}}
& 1.763 \\

NOR
& \multicolumn{2}{c}{\shortstack{498.96\\(0.00\%)}}
& 498.98
& \multicolumn{2}{c}{\shortstack{0.503\\(0.00\%)}}
& 0.503 \\

OR
& \multicolumn{2}{c}{\shortstack{201.26\\(0.05\%)}}
& 201.36
& \multicolumn{2}{c}{\shortstack{2.103\\(0.02\%)}}
& 2.103 \\

XOR
& \multicolumn{2}{c}{\shortstack{222.02\\(0.18\%)}}
& 221.62
& \multicolumn{2}{c}{\shortstack{2.083\\(0.00\%)}}
& 2.082 \\

XNOR
& \multicolumn{2}{c}{\shortstack{194.43\\(0.16\%)}}
& 194.13
& \multicolumn{2}{c}{\shortstack{2.321\\(0.69\%)}}
& 2.337 \\

\midrule
\multicolumn{7}{l}{\textbf{Unreliable}} \\
\midrule
& Recovered & Origin & True
& Recovered & Origin & True \\
\cmidrule(r){2-4}\cmidrule(l){5-7}

AND
& \shortstack{17.36\\(0.47\%)}
& \shortstack{37.95\\(117.54\%)}
& 17.44
& \shortstack{4.595\\(0.03\%)}
& \shortstack{4.568\\(0.63\%)}
& 4.597 \\

NAND
& \shortstack{26.74\\(0.81\%)}
& \shortstack{38.19\\(43.96\%)}
& 26.53
& \shortstack{2.030\\(0.05\%)}
& \shortstack{2.041\\(0.50\%)}
& 2.031 \\

NOR
& \shortstack{29.16\\(0.06\%)}
& \shortstack{111.25\\(281.71\%)}
& 29.14
& \shortstack{2.554\\(0.05\%)}
& \shortstack{0.532\\(79.18\%)}
& 2.555 \\

OR
& \shortstack{21.78\\(0.27\%)}
& \shortstack{44.93\\(106.83\%)}
& 21.72
& \shortstack{2.497\\(0.11\%)}
& \shortstack{2.450\\(2.02\%)}
& 2.500 \\

XOR
& \shortstack{24.16\\(0.07\%)}
& --
& 24.17
& \shortstack{2.737\\(0.16\%)}
& --
& 2.741 \\

XNOR
& \shortstack{25.27\\(1.04\%)}
& \shortstack{44.82\\(79.26\%)}
& 25.01
& \shortstack{3.120\\(1.89\%)}
& \shortstack{5.699\\(86.10\%)}
& 3.062 \\

\bottomrule
\end{tabular}

\vspace{2pt}
\scriptsize
Values in parentheses denote absolute relative errors
with respect to TCAD reference.
``--'' indicates a failed simulation.
\end{table}

\section{Conclusion and Future Work}
\label{sec:conclusion}

\liorlyu{
This paper presents a reliability-aware GNN-based TCAD surrogate modeling framework for efficient DTCO. The proposed framework enables unified prediction of I--V, C--V, and internal electrostatic potential distributions while introducing CGER to quantify predictive uncertainty. A reliability assessment further identifies unreliable predictions without requiring additional TCAD ground truths. For unreliable configurations, sampling guided by uncertainty and sparse recovery refines the device characteristics using limited TCAD samples without retraining the surrogate model. Experimental results demonstrate accurate device characterization, reliable uncertainty quantification, and close agreement with TCAD-based references in circuit-level simulations.
Compared with conventional TCAD simulation, GNN inference achieves a 3298.1$\times$ speedup, while sparse sampling \& recovery provides a 27.9$\times$ acceleration. Furthermore, the average complete DTCO trajectory achieves a 58.2$\times$ end-to-end speedup. These results demonstrate the potential of reliability-aware TCAD modeling for accurate and efficient DTCO.}
\liorlyu{
Future work will focus on extending the current benchmark to incorporate additional process variations and physical effects. We also aim to extend the proposed framework toward co-optimization across device, layout and circuit design, and optimize the trade-off between efficiency and reliability.
}

\end{document}